\documentclass[11pt,a4paper]{article}

\usepackage{graphicx}
\usepackage{subcaption}
\usepackage{booktabs}
\usepackage{multirow}
\usepackage{array}
\usepackage{enumitem}

\usepackage{amsmath}
\usepackage{amssymb}
\usepackage{mathtools}
\usepackage{amsthm}

\usepackage{preprint}
\usepackage[capitalize,noabbrev]{cleveref}

\theoremstyle{plain}
\newtheorem{theorem}{Theorem}[section]
\newtheorem{proposition}[theorem]{Proposition}

\theoremstyle{definition}

\newtheorem{example}[theorem]{Example}
\theoremstyle{remark}

\newcommand{\dose}{\delta}

\newcommand{\IDM}{IDM}                                   %
\newcommand{\Expert}{Expert Demos}                       %
\newcommand{\ExpertID}{Expert Demos\,+\,\IDM{}}          %
\newcommand{\Excited}{Action Excitation}                 %
\newcommand{\Ours}{Action Excitation\,+\,\IDM{}}         %

\title{A²-JEPA: From Continuation to Consequences,\\Learning Action Dynamics in JEPA World Models}
\author{%
  Jin Li\textsuperscript{1,*}\quad
  Yijun Shen\textsuperscript{4,*}\quad
  Mingxi Huang\textsuperscript{1}\quad
  Boyao Yang\textsuperscript{1}\\
  Jingheng Ma\textsuperscript{5}\quad
  Zhiwei Yu\textsuperscript{4,\dag}\quad
  Sen Cui\textsuperscript{1,2,3,5,\dag,\ddag}\quad
  Changshui Zhang\textsuperscript{1,2,3,\dag}\\[4pt]
  {\color{black}\textsuperscript{\ddag}Project Leader: Sen Cui}%
}
\affiliation{%
  \textsuperscript{1}Department of Automation, Tsinghua University\\
  \textsuperscript{2}Beijing National Research Center for Information Science and Technology, Tsinghua University\\
  \textsuperscript{3}Institute for Artificial Intelligence, Tsinghua University\\
  \textsuperscript{4}Beijing Academy of Artificial Intelligence\\
  \textsuperscript{5}Tensorwell%
}
\correspondence{%
  \textsuperscript{*}Equal contribution.\quad
  \textsuperscript{\dag}Corresponding authors.\quad
  \textsuperscript{\ddag}Project leader.%
}
\reportdate{December 14, 2026}
\projectpage{https://jinnnn.dev/a2-jepa/}

\reportabstract{%
Joint-embedding predictive architecture (JEPA) world models have proven effective for goal-conditioned planning in latent space.
However, they are often trained on expert demonstrations, limiting their ability to generalize to goals beyond expert trajectories.
Most existing methods improve the planner or the model, but leave this data limitation unaddressed.
We argue that expert-trained models learn continuation rather than consequences, because the expert's action is almost entirely determined by the state.
We propose A²-JEPA, a framework that combines action excitation with action inference.
Action excitation perturbs the expert's commands during data collection to expose the consequences of different actions, while action inference uses inverse dynamics to predict the executed actions during training, keeping the representation sensitive to them.
Across seven Meta-World tasks, A²-JEPA raises success on goals beyond expert trajectories from $23.9\%$ to $71.9\%$, and its excitation strategy generalizes to other planners and world models.%
}

\hypersetup{
  pdftitle={A²-JEPA: From Continuation to Consequences, Learning Action Dynamics in JEPA World Models},
  pdfauthor={Jin Li, Yijun Shen, Mingxi Huang, Boyao Yang, Jingheng Ma, Zhiwei Yu, Sen Cui, Changshui Zhang},
  pdfkeywords={World Models, JEPA, Action Excitation, Action Inference, Inverse Dynamics}
}

\begin{document}

\makecovercard
\noindent\begin{minipage}{\textwidth}
\centering
\captionsetup{hypcap=false,font=small,skip=6pt}
\includegraphics[width=\textwidth]{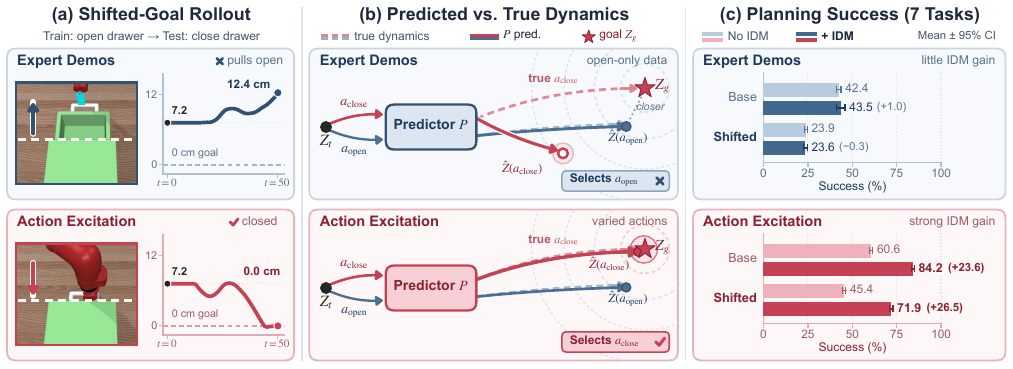}
\captionof{figure}{\textbf{Action excitation helps world models learn consequences and makes inverse dynamics effective.} \textbf{(a)}~Trained only on drawer-opening demonstrations, LeWM pulls the drawer further open when asked to close it. With action excitation, it closes the drawer. \textbf{(b)}~Illustration of the cause. The expert-trained predictor wrongly places $a_{\mathrm{close}}$ farther from the goal $Z_g$ than $a_{\mathrm{open}}$, so the planner selects $a_{\mathrm{open}}$. With action excitation, its predictions are closer to the true dynamics. \textbf{(c)}~Inverse dynamics (\IDM{}) brings little gain with expert demonstrations, but with action excitation it improves success on base goals (along expert trajectories) and shifted goals (beyond them).}
\label{fig:teaser}
\end{minipage}\par

\maketocpage

\section{Introduction}
\label{sec:intro}

World models learn how the environment responds to actions, allowing agents to plan before they act~\citep{ha2018worldmodels,hafner2019planet,lecun2022path}.
To plan toward different goals, a world model must predict the consequences of different actions.
However, existing models, including joint-embedding predictive architectures (JEPAs)~\citep{zhou2025dinowm,sobal2025pldm,lewm}, are often trained on expert demonstrations, which cover only the expert's own trajectories.
As a result, they struggle to generalize to goals beyond these trajectories~\citep{anygoal}.
For example, a model trained on drawer-opening demonstrations may open drawers well but fail to close them (\cref{fig:teaser}a).
This raises a central question: \textbf{How can a JEPA world model learn from an expert yet plan toward goals the expert never demonstrated?}

Existing work largely treats this as a planning or modeling problem.
Planning methods learn action priors, latent skills, or policy heads from demonstrations~\citep{fu2026lewam,sun2026intact,skilljepa2026}.
Modeling methods regularize the latent space and its dynamics~\citep{balestriero2025lejepa,wang2026straightening}, or add an inverse-dynamics loss to capture action information~\citep{sobal2025pldm,ivashkov2026smwm,slim2026,toso2026}.
However, these methods overlook the limited action variation in expert demonstrations, which leaves the consequences of alternative actions largely unseen during training.

We observe that this limited variation is a key reason why expert-trained models struggle with new goals.
An expert tends to take the same action whenever it reaches a given state, so its action is almost entirely determined by the state.
A model can therefore predict what comes next without learning what other actions would cause.
In other words, it learns continuation rather than consequences.
Indeed, expert-trained models often fail to tell which action brings the scene closer to the goal.
When asked to close a drawer, the planner may even pull it further open (\cref{fig:teaser}a,b).

This observation suggests that improving generalization should start with the data.
By varying the expert's actions during data collection, we allow the model to see the consequences of different actions, which brings its predictions closer to the true dynamics (\cref{fig:teaser}b).
However, varied data alone may not be enough, as the model can still collapse and predict nearly the same outcome for different actions.
Inverse dynamics helps prevent this by requiring the model to recover the action taken between two consecutive observations, which keeps different actions distinguishable.
At the same time, inverse dynamics also relies on varied actions, because an expert's action can largely be guessed from the current state alone.
This leads to our key insight that action variation and inverse dynamics are complementary.

Building on this insight, we introduce A²-JEPA, a simple framework that combines \emph{action excitation} with \emph{action inference} (\mbox{\cref{fig:method}}).
During data collection, action excitation adds noise to the expert's command at each step and records the action that is actually executed.
During training, an inverse-dynamics head predicts this executed action from two consecutive embeddings, alongside standard forward prediction.
Neither component changes the model or the planner at deployment.

We evaluate A²-JEPA on seven Meta-World manipulation tasks~\citep{yu2019metaworld}, with both base goals along expert trajectories and shifted goals beyond them~\citep{anygoal}.
At the same data budget, action excitation alone raises average shifted-goal success from $23.9\%$ to $45.4\%$, and adding inverse dynamics further raises it to $71.9\%$.
By contrast, adding inverse dynamics to expert demonstrations brings almost no gain on average (\cref{fig:teaser}c), confirming their complementarity.
Further analysis shows that action excitation helps the model select the better action on most tasks, and inverse dynamics improves this further and prevents collapse.

In summary, our contributions are threefold:\nopagebreak
\begin{itemize}[leftmargin=14pt,itemsep=2pt,topsep=2pt,parsep=0pt,beginpenalty=10000]
\item We identify limited action variation in expert demonstrations as a key reason why JEPA world models struggle on new goals, and show that the same limitation reduces the benefit of inverse dynamics.
\item We propose A²-JEPA, a simple framework that combines action excitation in data collection with action inference in training to learn the consequences of different actions.
\item We demonstrate on seven manipulation tasks that A²-JEPA greatly improves planning toward shifted goals, and that action excitation also benefits most other planners and world models we test.
\end{itemize}

\section{Related Work}
\label{sec:related}

\textbf{Latent World Models and Planning.}
World models learn dynamics in a compact latent space and use them for planning and control~\citep{ha2018worldmodels,hafner2019planet,hafner2025dreamerv3}.
JEPA world models predict future embeddings rather than reconstructing observations~\citep{lecun2022path,assran2025vjepa2}.
Some build on frozen pretrained features~\citep{zhou2025dinowm}, while others learn features and dynamics jointly, with regularization to avoid collapse~\citep{sobal2025pldm,bardes2022vicreg,lewm,balestriero2025lejepa}.
To improve planning, recent methods learn action priors or skills from demonstrations~\citep{skilljepa2026,sun2026intact,fu2026lewam}, refine the architecture~\citep{terver2025jepawms}, smooth the latent dynamics~\citep{wang2026straightening,agrawal2025awm}, or encourage action sensitivity~\citep{aim2026}.
Despite this progress, recent evaluations show that these models still struggle with goals beyond expert trajectories~\citep{anygoal} and often mispredict action effects~\citep{gaggar2026consequences,gonzalezlaiz2026understanding}.
We instead start from how training data are collected, and keep the model and planner unchanged at deployment.

\textbf{Inverse Dynamics and Action Identifiability.}
Inverse dynamics has long been used to learn action-relevant representations~\citep{agrawal2016poke,pathak2017curiosity} and to infer actions from observations~\citep{torabi2018bco,baker2022vpt}.
In latent world models, it is often added as an auxiliary loss to prevent collapse and preserve action information~\citep{sobal2025pldm,ivashkov2026smwm,slim2026}.
However, how its benefit depends on the training data is rarely studied.
Recent theory highlights the role of action variation.
When actions vary little in a given state, a world model can fit its training data well yet mispredict the effects of other actions~\citep{ident2026,forkjepa2026}, echoing the need for varied inputs in system identification~\citep{ljung1999system,forssell1999closed}.
Closest to our work, \citet{toso2026} prove that inverse dynamics preserves information needed for control in linear systems, but they assume sufficiently varied actions, which expert demonstrations rarely provide.
We therefore study when action variation makes inverse dynamics useful for planning.

\textbf{Data Collection and Exploration.}
In offline reinforcement learning, exploratory data can matter as much as the algorithm~\citep{yarats2022exorl}.
World models can also be trained on data from exploration without an expert~\citep{sekar2020plan2explore}.
In imitation learning, DART adds noise to the expert's actions~\citep{laskey2017dart}, and DAgger queries the expert at states visited by the learner~\citep{ross2011dagger}.
These imitation methods record the expert's intended action so that the policy learns to recover from errors, whereas a world model needs the action that was actually executed to learn its consequences.
Posterior behavioral cloning trains a policy to cover the demonstrator's actions for more effective finetuning, but it changes how the policy is trained rather than how the data are collected~\citep{wagenmaker2026postbc}.

\textbf{Action Variation in World Models.}
Recent work also varies actions to train world models, but obtains this variation differently.
Online world modeling repeatedly runs the planner in the simulator and finetunes the model on the resulting trajectories~\citep{agrawal2025awm}.
Other work compares different actions from the same simulator state, which requires resetting the simulator~\citep{forkjepa2026}.
Several studies add noise to demonstrations~\citep{wap2026,gaggar2026consequences}, but do not study how the noise affects planning.
Concurrent work adds correlated noise to a policy's actions to train a video world model~\citep{won2026affect}, whereas we study how varied expert demonstrations work together with inverse dynamics in JEPA world models.
Counterfactual world models instead correct predictions at test time and assume that the data already cover the actions of interest~\citep{balestriero2026cwm}.
In contrast, our approach collects varied actions in a single pass without resets, and we show that its planning gains come from the executed actions rather than from wider state coverage alone.

\section{Method}
\label{sec:method}

\begin{figure}[t]
\centering
\includegraphics[width=\textwidth]{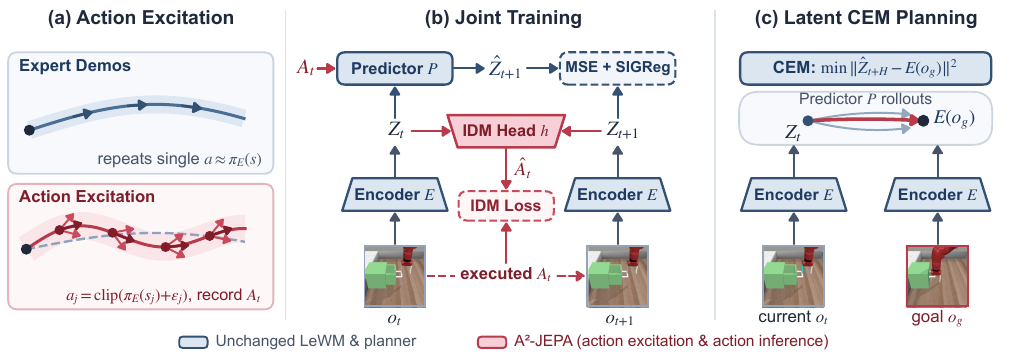}
\caption{\textbf{Overview of A²-JEPA.} \textbf{(a)}~Expert demonstrations repeat nearly the same action in each state, while action excitation adds noise to the expert's commands and records the executed actions. \textbf{(b)}~During training, the predictor predicts the next embedding, and for action inference the \IDM{} head predicts the executed action block $A_t$ from two consecutive embeddings. \textbf{(c)}~At test time, CEM plans toward the goal.}
\label{fig:method}
\end{figure}

In this section, we introduce the problem setup (\cref{sec:method-setup}) and analyze the limits of expert demonstrations (\cref{sec:method-diagnosis}).
Motivated by this analysis, we then present the two components of A²-JEPA (\cref{fig:method}), action excitation (\cref{sec:method-excitation}) and action inference (\cref{sec:method-idm}).
All proofs are provided in \cref{sec:theory}.

\subsection{Problem Setup}
\label{sec:method-setup}

\textbf{World Model.}
A²-JEPA builds on LeWM~\citep{lewm}, a JEPA world model that consists of an encoder $E$ and a predictor $P$.
The encoder maps each observation $o_t$ to an embedding $Z_t = E(o_t)$.
Between two consecutive observations, the agent executes an action block $A_t$.
The history $X_t$ contains the current and past embeddings and the past action blocks.
Given $X_t$ and $A_t$, the predictor estimates the next embedding as $\hat{Z}_{t+1} = P(X_t, A_t)$.
The two modules are trained jointly with
\begin{equation}
  \mathcal{L}_{\mathrm{LeWM}} = \mathrm{MSE}(\hat{Z}_{t+1}, Z_{t+1}) + \beta \mathcal{L}_{\mathrm{SIGReg}},
  \label{eq:lewm-loss}
\end{equation}
where the first term is the forward prediction loss, and SIGReg is a regularizer that encourages the embeddings to follow a Gaussian distribution, with its strength controlled by $\beta$.
The training data are collected by running an expert policy $\pi_E$ under a fixed interaction budget.

\textbf{Planning.}
At test time, the model is given a goal image $o_g$ and plans in the embedding space.
For a candidate sequence of $H$ action blocks, the predictor is applied step by step to obtain the predicted outcome $\hat{Z}_{t+H}$.
The planner then searches for the sequence whose predicted outcome is closest to the goal,
\begin{equation}
  \min_{A_t, \ldots, A_{t+H-1}} \big\|\hat{Z}_{t+H} - E(o_g)\big\|^2,
  \label{eq:planning}
\end{equation}
using the cross-entropy method (CEM)~\citep{rubinstein1999cem}, which repeatedly samples candidate action sequences and refines them toward the lower-cost ones.
The goal may lie beyond the expert's trajectories.
To reach it, the model must correctly compare actions that the expert rarely takes.

\subsection{Limits of Expert Demonstrations}
\label{sec:method-diagnosis}

As \cref{fig:teaser}a shows, a model trained on expert demonstrations can fail on new goals.
To understand why, we first measure how much the expert's actions vary once the history is known.
Let $\mu_t = \mathbb{E}[A_t \mid X_t]$ be the mean action given the history.
For any unit direction $v$ in action space, we define the conditional action variance as
\begin{equation}
  q(v) = \mathbb{E}\!\left[\big(v^\top (A_t - \mu_t)\big)^2\right].
  \label{eq:cond-var}
\end{equation}
This quantity is similar to persistent excitation in system identification~\citep{ljung1999system,forssell1999closed}.
When the expert's action is nearly determined by the history, $q(v)$ is close to zero.
In line with recent theory~\citep{ident2026,forkjepa2026}, the following proposition shows why this is a problem for comparing actions.

\begin{proposition}
\label{prop:sec3-forward}
For a fixed encoder, let $L(P) = \mathbb{E}\|Z_{t+1} - P(X_t, A_t)\|^2$ be the forward prediction loss, and let $F = \mathbb{E}[Z_{t+1} \mid X_t, A_t]$ be the predictor that minimizes it. Assume that $A_t$ and $Z_{t+1}$ have finite second moments. For any unit direction $v$ and latent vector $b$, the predictor $P_b = F + b\,v^\top (A_t - \mu_t)$ satisfies
\[
  L(P_b) - L(F) = \|b\|^2 q(v).
\]
\end{proposition}

Compared with $F$, $P_b$ shifts the difference between the predicted outcomes of two action blocks $A$ and $A'$ by $b\,v^\top (A - A')$, so it can compare them incorrectly.
However, when $q(v)$ is close to zero, even a large shift barely increases the loss.
The model can therefore fit the expert data well yet mispredict the effects of other actions.
Empirically, across all seven Meta-World tasks, the direction-averaged conditional variance $\operatorname{tr}(\mathbb{E}[\operatorname{Cov}(A_t \mid s_t)]) / d_a$ on standardized five-step action blocks lies in only $0.019$--$0.066$ under \Expert{}.

\subsection{Action Excitation}
\label{sec:method-excitation}

\textbf{Perturbed Data Collection.}
To make the actions more varied, action excitation adds noise to the expert's command $\tilde{a}_j = \pi_E(s_j)$ at each environment step $j$ and executes
\begin{equation}
  a_j = \mathrm{clip}_{[-1,1]}(\tilde{a}_j + \varepsilon_j),
  \label{eq:action-excitation}
\end{equation}
where $s_j$ is the current state and $\varepsilon_j$ is independent zero-mean Gaussian noise.
The noise in each action dimension is scaled by the standard deviation of the expert's actions, with the same factor for all tasks.
We record the executed action $a_j$ rather than the expert's command $\tilde{a}_j$, so that each transition is paired with the action that caused it.
These executed actions make up the action blocks $A_t$.

The expert then chooses its next command from the resulting state, so it keeps pursuing the task despite the noise.
Unlike data from fully random actions, which rarely succeed, the collected data contain varied actions while staying relevant to the task.
This process requires no additional demonstrations or simulator resets.

\textbf{Effect on Forward Prediction.}
Because the noise is independent of the state, the executed action is no longer determined by the history alone, raising the direction-averaged conditional variance by more than an order of magnitude to $0.923$--$2.061$ across the seven tasks.
By \cref{prop:sec3-forward}, predicting the effects of actions incorrectly now leads to a higher loss.
Forward prediction therefore encourages the model to learn the consequences of different actions rather than continuation.

\subsection{Action Inference}
\label{sec:method-idm}

\textbf{Collapse under Joint Training.}
\Cref{prop:sec3-forward} assumes a fixed encoder, but in practice the encoder is trained jointly with the predictor, so the prediction target also comes from the encoder.
The encoder may therefore discard information about how actions change the scene without increasing the loss.
SIGReg does not prevent this, because it only constrains the distribution of the embeddings, not what they encode.
Once this information is lost, the model predicts nearly the same outcome for different actions, and the planner can no longer tell which one is better.
We refer to this failure as collapse.
Since varied actions alone may not prevent collapse, we also add action inference, which trains the model to infer the executed action through inverse dynamics.

\textbf{Joint Training Objective.}
Following prior work~\citep{sobal2025pldm,ivashkov2026smwm}, we add an inverse-dynamics (\IDM{}) head $h$ that predicts the executed action block $A_t$ from two consecutive embeddings $Z_t$ and $Z_{t+1}$.
Both embeddings come from the encoder.
We do not use the predicted embedding $\hat{Z}_{t+1}$, because the predictor already receives $A_t$ as input and could simply pass it on.
The encoder, predictor, and head are trained jointly with
\begin{equation}
  \mathcal{L} = \mathcal{L}_{\mathrm{LeWM}} + \lambda\,\mathrm{MSE}\!\big(h(Z_t, Z_{t+1}), A_t\big),
  \label{eq:total-loss}
\end{equation}
where $\lambda$ controls the strength of \IDM{}.
This term encourages the encoder to keep executed-action information.
The \IDM{} head is discarded after training, so the model and planner remain unchanged at test time.

\textbf{Effect on the Encoder.}
We now analyze how much the \IDM{} prediction error increases if the encoder discards a single feature of $Z_{t+1}$ that responds to the executed action.

\begin{proposition}
\label{prop:sec3-inverse}
Let $U = v^\top (A_t - \mu_t)$ and $q = q(v)$. Let $Y$ be a scalar feature of $Z_{t+1}$, and let $\mathcal{G}$ contain $Z_t$ and the other features of $Z_{t+1}$. Suppose that $\mathbb{E}[v^\top A_t \mid \mathcal{G}] = v^\top \mu_t$ and $Y - \mathbb{E}[Y \mid \mathcal{G}] = \alpha U + \varepsilon$, where $\alpha$ is a constant, $\mathbb{E}[U\varepsilon] = 0$, and $\mathbb{E}[\varepsilon^2] = \sigma^2$. Then discarding $Y$ increases the minimum mean squared error of predicting $v^\top A_t$ by some $\Delta$ that satisfies
\[
  \frac{\alpha^2 q^2}{\alpha^2 q + \sigma^2} \le \Delta \le q.
\]
\end{proposition}

With expert demonstrations, $q$ is close to zero, so discarding the feature barely increases the \IDM{} error, and inverse dynamics can do little to prevent it.
With action excitation, $q$ becomes larger, which raises the lower bound on this increase in error, so inverse dynamics encourages the encoder to keep the feature.
Therefore, the two components are complementary.
Action excitation provides the varied actions that inverse dynamics relies on, and inverse dynamics keeps the representation sensitive to these actions.

\FloatBarrier

\section{Experiments}
\label{sec:exp}

In this section, we evaluate A²-JEPA and its two components on shifted goals across seven manipulation tasks (\cref{sec:exp-main}), and test whether action excitation also benefits other planners and world models (\cref{sec:exp-gen}).
Further analysis and ablations follow in \cref{sec:analysis}.

\subsection{Experimental Setup}
\label{sec:exp-setup}

\textbf{Tasks and Goals.}
We evaluate on seven manipulation tasks from Meta-World~\citep{yu2019metaworld}, a common benchmark for planning with world models~\citep{hansen2024tdmpc2}.
These tasks cover pushing, sliding, and picking objects, as well as operating articulated objects such as drawers, windows, and door locks.
For each task, we first consider \emph{base goals} along the expert's trajectories.
However, a model can reach these goals by simply continuing what the expert does, without learning the consequences of other actions.
To test whether it has learned these consequences, we follow AnyGoal~\citep{anygoal} and further consider \emph{shifted goals} beyond the expert's trajectories.
They include \emph{effector-only} goals, which require moving the end-effector while keeping the object in place, and \emph{object-reverse} goals, which require moving the object in the opposite direction, such as closing a drawer that the expert only opens.
We report shifted-goal success as the average over the two types.
An episode succeeds if both the end-effector and the object reach their goal positions.

\textbf{Baselines.}
We build on LeWM~\citep{lewm} with its CEM planner.
A²-JEPA (\emph{\Ours{}}) trains LeWM on perturbed demonstrations with inverse dynamics.
To separate the two components, we compare it with three variants: \emph{\Expert{}}, trained on expert demonstrations; \emph{\ExpertID{}}, which further adds inverse dynamics; and \emph{\Excited{}}, trained on perturbed demonstrations without inverse dynamics.
We also compare with other planners, including search methods on LeWM and planners with learned action priors or policies, and with several other world models (\cref{sec:exp-gen}).

\textbf{Training and Evaluation.}
The four LeWM models use the same number of demonstrations, the same initial states, and the same training settings.
They also share the same CEM planner and are evaluated on the same pairs of start states and goals.
Key settings are summarized in \cref{tab:setup}.

\begin{table}[!hb]
\centering
\caption{\textbf{Data-collection, training, and evaluation settings for LeWM.} All four LeWM variants share the same budget, architecture, optimizer, and CEM planner across the seven Meta-World tasks.}
\label{tab:setup}
\footnotesize
\renewcommand{\arraystretch}{1.14}
\setlength{\tabcolsep}{6pt}
\newcommand{\tabsec}[1]{\multicolumn{2}{@{}l}{\setlength{\fboxsep}{2.5pt}\colorbox{trtabsecbg}{\bfseries\color{traccent}#1}}}
\begin{tabular*}{\textwidth}{@{\extracolsep{\fill}}l l@{}}
\toprule
Setting & Value \\
\midrule
\tabsec{Data collection} \\[2pt]
Training episodes & $3{,}000$ per task (matched initial states) \\
Episode length & $100$ steps ($150$ on Pick-place and Bin-pick) \\
Action excitation & Per-step Gaussian noise, $\sigma = 1.5\times$ expert std per coordinate, clipped to $[-1, 1]$ \\
\midrule
\tabsec{Model and training} \\[2pt]
Architecture & ViT-tiny encoder ($224\times 224$, patch $14$); $6$-layer causal predictor (frame-skip $5$) \\
Loss weights & SIGReg $\beta = 0.09$; $3$-layer MLP \IDM{} head (width $256$), $\lambda = 30$ (discarded at test time) \\
Optimization & AdamW (lr $5\times 10^{-5}$, weight decay $10^{-3}$, batch size $128$), $20$ epochs \\
\midrule
\tabsec{Planning and evaluation} \\[2pt]
CEM planner & $300$ candidates $\times$ $30$ iterations, $30$ elites; $5$-block horizon, $5$-block replanning \\
Evaluation & $300$ start--goal pairs per split; $5$ training seeds ($3$ for supporting comparisons) \\
Success criterion & End-effector within $5$\,cm and object within $2$--$3$\,cm within $50$ steps \\
\bottomrule
\end{tabular*}
\end{table}

\subsection{Main Results on LeWM}
\label{sec:exp-main}

\textbf{Overall Performance.}
As shown in \cref{tab:main}, A²-JEPA achieves the highest success on shifted goals across all seven tasks, raising the average from $23.9\%$ to $71.9\%$.
It also substantially improves success on base goals.
Learning consequences therefore helps not only on new goals but also on the goals that the expert demonstrates.
In contrast, LeWM trained on expert demonstrations succeeds on many base goals, but its success on shifted goals is close to that of random actions.
These results show that, with the same number of demonstrations, a model can learn to plan toward goals well beyond the expert's own trajectories.

\begin{table}[t]
\centering
\caption{\textbf{Shifted-goal and base-goal planning success of LeWM on seven manipulation tasks (\%).}
Shifted-goal success averages the effector-only and object-reverse goals, and random actions give a model-free reference.
\Ours{} is A²-JEPA.
\textbf{Bold} marks the highest success rate in each column within each split.}
\label{tab:main}
\footnotesize
\renewcommand{\arraystretch}{1.14}
\setlength{\tabcolsep}{0pt}
\begin{tabular*}{\textwidth}{@{\extracolsep{\fill}}ll rrrrrrr r@{}}
\toprule
Goal Split & Method & Push & Drawer & Pick-place & Plate-slide & Bin-pick & Window & Door-lock & Mean \\
\midrule
  \multirow{5}{*}{Shifted goals} & Random actions       & 17.3 & 25.7 & 26.8 & 20.3 & 21.5 & 19.8 & 17.4 & 21.2 \\
   & \Expert{}            & 24.9 & 28.3 & 28.1 & 15.7 & 27.2 & 22.4 & 20.9 & 23.9 \\
   & \ExpertID{}          & 30.8 & 24.7 & 25.7 & 15.6 & 27.0 & 21.7 & 20.0 & 23.6 \\
   & \Excited{}           & 61.6 & 85.2 & 55.0 & 32.6 & 50.8 & 18.3 & 14.4 & 45.4 \\
   & \textbf{\Ours{}}     & \textbf{85.4} & \textbf{87.9} & \textbf{71.3} & \textbf{51.6} & \textbf{70.8} & \textbf{78.9} & \textbf{57.6} & \textbf{71.9} \\
\midrule
  \multirow{5}{*}{Base goals} & Random actions       & 9.5 & 7.3 & 16.4 & 10.6 & 9.6 & 3.7 & 1.1 & 8.3 \\
   & \Expert{}            & 56.8 & 72.7 & 55.3 & 31.3 & 33.0 & 30.9 & 17.0 & 42.4 \\
   & \ExpertID{}          & 56.7 & 71.9 & 59.6 & 27.1 & 31.8 & 35.5 & 21.7 & 43.5 \\
   & \Excited{}           & 92.1 & 98.2 & 76.5 & 62.3 & \textbf{77.9} & 12.3 & 4.9 & 60.6 \\
   & \textbf{\Ours{}}     & \textbf{95.6} & \textbf{98.6} & \textbf{99.1} & \textbf{78.8} & 76.3 & \textbf{83.8} & \textbf{57.3} & \textbf{84.2} \\
\bottomrule
\end{tabular*}
\end{table}

\textbf{Complementary Components.}
The comparison among the four variants shows that the two components are complementary.
Action excitation not only improves LeWM on its own, raising the average success on shifted goals to $45.4\%$, but also makes inverse dynamics effective, which further raises it to $71.9\%$.
In contrast, adding inverse dynamics to expert demonstrations brings almost no gain on average.
On every task, inverse dynamics helps more with perturbed demonstrations than with expert demonstrations.
This is most evident on Window and Door-lock, where neither component helps on its own but combining them leads to a large improvement.
Since inverse dynamics is common in prior world models, these results suggest that action excitation complements existing methods rather than replacing them.

\subsection{Generalization to Other Planners and World Models}
\label{sec:exp-gen}

\textbf{Other Planners.}
A better planner alone does not make up for the limited data.
\Cref{tab:baselines} (left) compares four other search methods on Push and Drawer, namely iCEM~\citep{pinneri2020icem}, MPPI~\citep{williams2017mppi}, gradient-based planning (GBP), and a hybrid of CEM and GBP, as well as three planners with learned action priors or policies, namely INTACT~\citep{sun2026intact}, LeWAM~\citep{fu2026lewam}, and Skill-JEPA~\citep{skilljepa2026}.
With expert demonstrations, all four search methods remain close to random actions.
With action excitation, all four search methods and most of the learned planners improve significantly.
These search methods rely on the world model to evaluate candidate actions, so a stronger search helps little when the model does not know their consequences.
This suggests that the main bottleneck is the training data rather than the planner.

\begin{table}[t]
\centering
\caption{\textbf{Shifted-goal success (\%) on Push and Drawer across planners, world models, and losses.}
In each pair of columns, the model is trained on expert demonstrations (Expert) or on the same number of perturbed demonstrations (Excitation), and \textbf{bold} marks the higher rate.
Search methods plan on LeWM without \IDM{}, while learned planners add their own action priors or policies.
LeWM\,+\,\IDM{} with Excitation is A²-JEPA.
$^\ast$SMWM drops SIGReg while keeping \IDM{}; $^\dagger$evaluated on $100$ test pairs per split.}
\label{tab:baselines}
\footnotesize
\renewcommand{\arraystretch}{1.06}
\setlength{\tabcolsep}{0pt}
\begin{minipage}[t]{0.486\textwidth}
\centering
\begin{tabular*}{\linewidth}[t]{@{\extracolsep{\fill}}l rr@{\hspace{6pt}} rr@{}}
\toprule
& \multicolumn{2}{c}{Push} & \multicolumn{2}{c}{Drawer} \\
\cmidrule(lr{6pt}){2-3}\cmidrule(l){4-5}
Planner / optimizer & Expert & Excitation & Expert & Excitation \\
\midrule
\multicolumn{5}{@{}l}{\emph{Alternative MPC optimizers on LeWM}\smash{$^\dagger$}} \\
iCEM           & 25.0 & \textbf{57.7} & 26.5 & \textbf{75.8} \\
MPPI           & 19.5 & \textbf{58.8} & 17.5 & \textbf{81.5} \\
GBP            & 24.7 & \textbf{55.8} & 17.8 & \textbf{86.7} \\
Hybrid CEM+GBP & 24.5 & \textbf{57.2} & 16.5 & \textbf{85.2} \\
\midrule
\multicolumn{5}{@{}l}{\emph{Learned planners and action priors}} \\
INTACT         & 47.1 & \textbf{58.7} & \textbf{56.1} & 48.1 \\
LeWAM          & 44.8 & \textbf{77.4} & 19.2 & \textbf{71.5} \\
Skill-JEPA     & 24.7 & \textbf{62.5} & 20.0 & \textbf{81.2} \\
\bottomrule
\end{tabular*}
\end{minipage}%
\hfill%
\begin{minipage}[t]{0.486\textwidth}
\centering
\begin{tabular*}{\linewidth}[t]{@{\extracolsep{\fill}}l rr@{\hspace{6pt}} rr@{}}
\toprule
& \multicolumn{2}{c}{Push} & \multicolumn{2}{c}{Drawer} \\
\cmidrule(lr{6pt}){2-3}\cmidrule(l){4-5}
Model / loss (CEM) & Expert & Excitation & Expert & Excitation \\
\midrule
LeWM                      & 24.9 & \textbf{61.6} & 28.3 & \textbf{85.2} \\
\textbf{LeWM\,+\,\IDM{}}  & 30.8 & \textbf{85.4} & 24.7 & \textbf{87.9} \\
SMWM\smash{$^\ast$}       & 34.8 & \textbf{93.3} & 22.9 & \textbf{89.2} \\
\midrule
\multicolumn{5}{@{}l}{\emph{Other world-model architectures}} \\
PLDM                      & \textbf{34.1} & 28.5 & 38.3 & \textbf{41.9} \\
PLDM\,+\,\IDM{}           & 39.4 & \textbf{47.7} & 24.7 & \textbf{53.8} \\
DINO-WM\smash{$^\dagger$} & 71.3 & \textbf{88.0} & 59.0 & \textbf{85.3} \\
DreamerV3                 & 25.1 & \textbf{61.2} & 27.6 & \textbf{76.1} \\
State WM                  & 42.2 & \textbf{95.4} & 40.3 & \textbf{92.7} \\
\bottomrule
\end{tabular*}
\end{minipage}
\end{table}

\textbf{Other World Models.}
The benefit of action excitation extends beyond LeWM.
\Cref{tab:baselines} (right) compares five other world models on Push and Drawer, including two JEPA models (SMWM~\citep{ivashkov2026smwm} and PLDM~\citep{sobal2025pldm}), a model with pretrained visual features (DINO-WM~\citep{zhou2025dinowm}), a reconstruction-based model (DreamerV3~\citep{hafner2025dreamerv3}), and a model that takes the simulator state as input (State WM).
Action excitation improves nearly all of them, and the two components remain complementary on PLDM, which has its own inverse-dynamics loss.
The gains also hold for DreamerV3, which is trained to reconstruct observations, so the problem is not specific to JEPA training.
Notably, even State WM, which receives the simulator state directly, still fails on most shifted goals with expert demonstrations but improves significantly with action excitation.
This suggests that better perception alone is not enough without varied actions in the data.

\section{Analysis and Ablations}
\label{sec:analysis}

We now examine where the planning gains originate, localize the role of inverse dynamics to the encoder (\cref{sec:ana-diag}), separate executed-action variation from state coverage, collection sources, and data scaling (\cref{sec:ana-data}), and show qualitative rollouts across additional tasks and goal splits (\cref{sec:ana-cases}).

\subsection{Action-Effect Diagnostics and Encoder Mechanism}
\label{sec:ana-diag}

\begin{figure}[!htbp]
\centering
\includegraphics[width=0.92\textwidth]{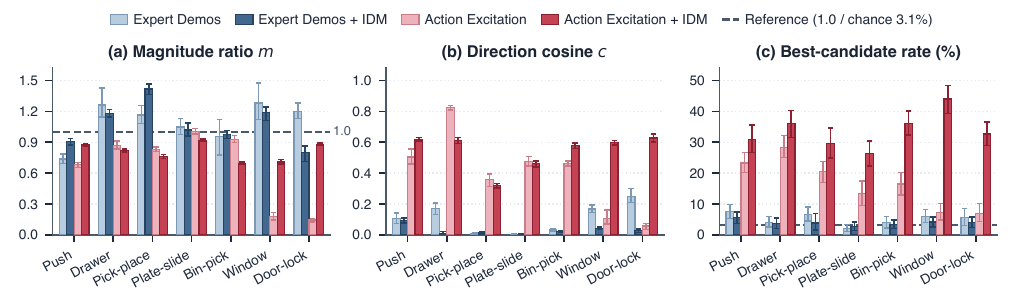}
\vspace{-4pt}
\caption{\textbf{Predicted action effects and candidate ranking of LeWM on shifted-goal states.} (a)~Magnitude ratio $m$ and (b)~direction cosine $c$ between predicted and true terminal-embedding differences. (c)~Best-candidate rate among $32$ candidate action sequences. Error bars show $95\%$ confidence intervals.}
\label{fig:diagnosis}
\end{figure}

To see where the planning gains come from, we test how well each model predicts the relative effects of different actions from the same state (\cref{fig:diagnosis}).
For two action sequences from the same state, the encoder maps their final observations to embeddings, and their difference is the true effect; given the start observation and the two sequences, the predictor estimates both final embeddings, and their difference is the predicted effect.
We compare them using the predicted-to-true magnitude ratio $m$ and direction cosine $c$.
Among $32$ candidate sequences, the model selects the one whose predicted outcome is closest to the goal, and the best-candidate rate measures how often it ends closest to the goal in the simulator.

\textbf{Effect of Action Excitation.}
Expert-trained models, with or without inverse dynamics, exhibit magnitude ratios near $1$ yet direction cosines near $0$ (\cref{fig:diagnosis}a,b).
Their predictions vary across actions at roughly the scale of true effects, but not in the true direction, so they rarely select the best candidate (\cref{fig:diagnosis}c).
On five of the seven tasks, action excitation substantially improves directional alignment and significantly increases best-candidate selection.
Varied actions thus teach the model which direction each action moves the scene, which expert demonstrations conceal.

\begin{figure}[!htbp]
\centering
\includegraphics[width=0.92\textwidth]{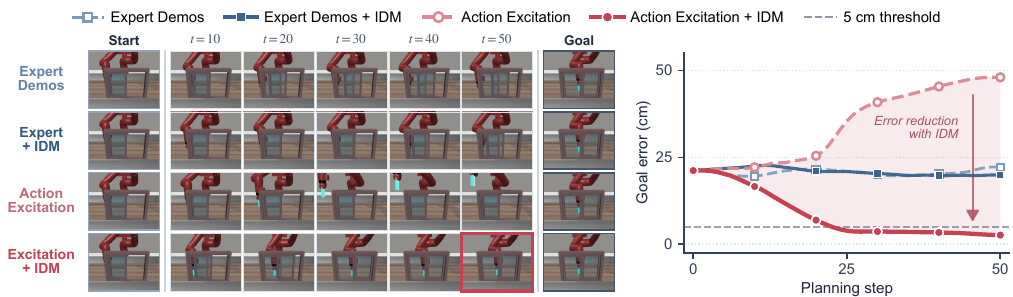}
\vspace{-4pt}
\caption{\textbf{Qualitative planning rollout on Window (object-reverse).}
\textbf{Left:} $50$-step CEM trajectories from the same \textbf{Start} to \textbf{Goal}; the red border at $t{=}50$ marks a rollout that ends at the goal.
\textbf{Right:} goal error $\max(\text{hand}, \text{object})$ over planning steps, with the dashed line at the $5$\,cm hand tolerance.
Both expert-trained models stall near the start and \Excited{} alone drifts away, while \Ours{} slides the window directly to the target.}
\label{fig:case-window}
\end{figure}

\textbf{Effect of Inverse Dynamics.}
With action excitation, inverse dynamics prevents collapse and improves candidate ranking on every task.
On Window and Door-lock, action excitation alone yields magnitude ratios of only $0.18$ and $0.14$, predicting nearly the same outcome for different actions.
Adding inverse dynamics restores the magnitude ratio to the level of the other tasks, sharply improves directional alignment, and raises the best-candidate rate across all seven tasks---including the five tasks without collapse.
\Cref{fig:case-window} illustrates how this affects closed-loop planning on Window: both expert-trained models make little progress, and \Excited{} alone drifts farther from the goal because the planner cannot distinguish candidate actions, whereas \Ours{} slides the window directly to the target and holds it.

\begin{figure}[t]
\centering
\includegraphics[width=0.98\textwidth]{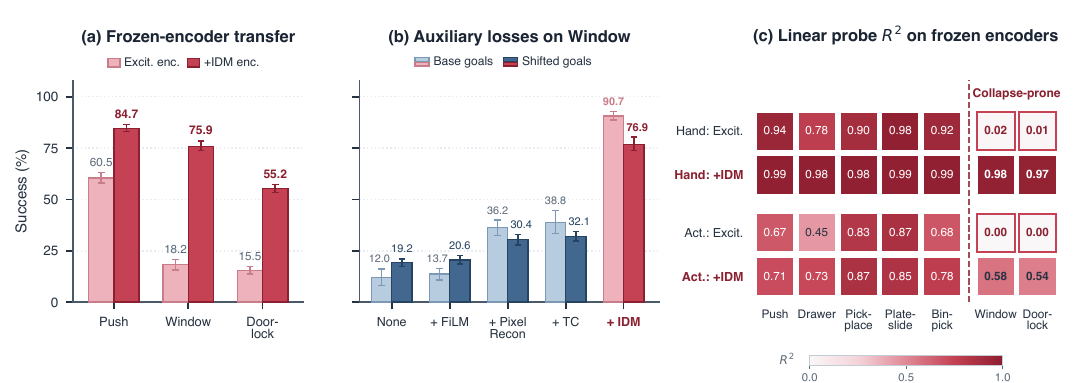}
\vspace{-4pt}
\caption{\textbf{Encoder-level mechanism evidence.} \textbf{(a)}~Frozen-encoder transfer: retraining a fresh predictor with forward loss alone recovers nearly all of the \IDM{} gain while the excitation-only encoder stays collapsed. \textbf{(b)}~Auxiliary losses on Window \Excited{}: FiLM, pixel reconstruction, and temporal regularization (TC) leave shifted-goal success low, whereas \IDM{} lifts both splits. \textbf{(c)}~Linear Ridge probe $R^2$ for hand position and executed actions across all seven tasks: \Excited{} alone collapses both to near zero on Window and Door-lock, which \IDM{} restores.}
\label{fig:mechanism}
\end{figure}

\textbf{Encoder-Level Mechanism.}
Three targeted probes localize both excitation-only collapse and the benefit of \IDM{} to the learned encoder (\cref{fig:mechanism}).
First, freezing a trained encoder and training a fresh predictor on excited data with the forward loss alone recovers nearly all of the joint-training \IDM{} gain on Push, Window, and Door-lock, while the \Excited{} encoder remains collapsed on the latter two (\cref{fig:mechanism}a).
Second, replacing \IDM{} on Window with stronger action conditioning (per-layer FiLM) or action-free regularizers (pixel reconstruction and temporal regularization, TC) brings limited base-goal gains and leaves shifted-goal success far below \Ours{} (\cref{fig:mechanism}b), showing that neither stronger conditioning nor static regularization substitutes for action-predictive supervision.
Third, linear Ridge probes on frozen encoders confirm that \Excited{} alone drives hand-position and executed-action decodability to near zero on Window and Door-lock, whereas \IDM{} restores both across all tasks (\cref{fig:mechanism}c).

\subsection{Data Coverage, Collection Sources, and Scaling}
\label{sec:ana-data}

\begin{figure}[b]
\centering
\includegraphics[width=0.95\textwidth]{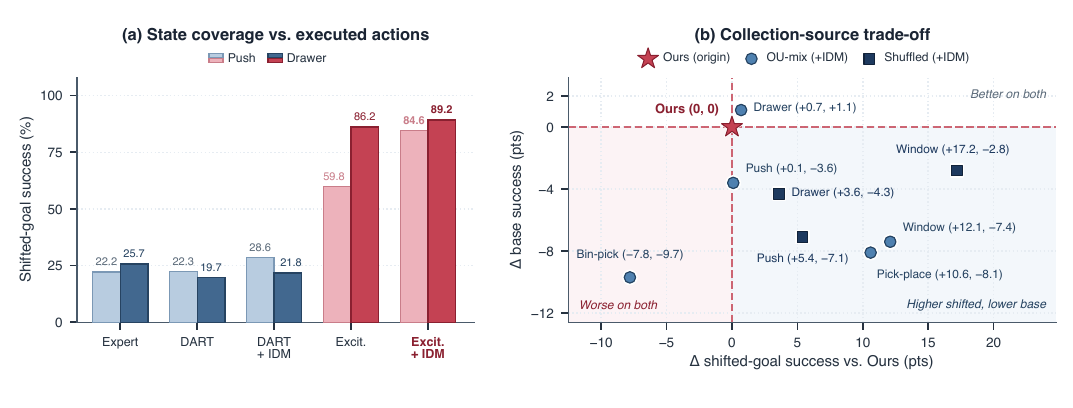}
\vspace{-4pt}
\caption{\textbf{Executed-action labeling and collection-source trade-offs.}
\textbf{(a)}~State coverage versus executed actions on Push and Drawer: keeping identical excited states while substituting expert commands (DART) removes nearly all shifted-goal gains even with \IDM{}.
\textbf{(b)}~Collection-source trade-off at a matched episode budget relative to closed-loop \Ours{} at the origin: open-loop OU-mix and shuffled replay generally trade base-goal accuracy for shifted-goal gains and underperform on Bin-pick.}
\label{fig:collection}
\end{figure}

\textbf{State Coverage versus Executed Actions.}
Wider state coverage alone does not explain the gains.
Perturbing the expert changes both the executed actions and the states visited afterward.
To separate the two, we follow DART~\citep{laskey2017dart} and keep the perturbed trajectories unchanged while replacing the executed actions with the expert's intended commands.
In \cref{fig:collection}a, this removes almost all shifted-goal gains even with \IDM{} and also degrades base-goal performance, because the expert's commands no longer match the transitions between consecutive frames.
The world model must therefore observe which action caused each transition.

\textbf{Alternative Collection Sources.}
To test whether our gains depend on one specific perturbation rule, we compare closed-loop \Ours{} at a matched episode budget against two open-loop alternatives (\cref{fig:collection}b): an equal mixture of expert and Ornstein--Uhlenbeck episodes (OU-mix), and open-loop replay of shuffled excited actions (Shuffled).
With \IDM{}, both open-loop sources achieve strong shifted-goal gains on several tasks, confirming that the benefit stems broadly from executed-action variation rather than one particular noise schedule.
However, open-loop replay consistently degrades base-goal performance and underperforms closed-loop excitation on harder grasping tasks such as Bin-pick, and reset-based action forking~\citep{forkjepa2026} also trails on both splits.
Closed-loop action excitation therefore provides a practical balance across base and shifted goals without requiring simulator resets.

\begin{figure}[!htbp]
\centering
\begin{minipage}[t]{0.485\textwidth}
\centering
{\reportfont\bfseries\footnotesize\color{trink}(a) Number of demonstrations}\par\vspace{2pt}
\includegraphics[width=\linewidth]{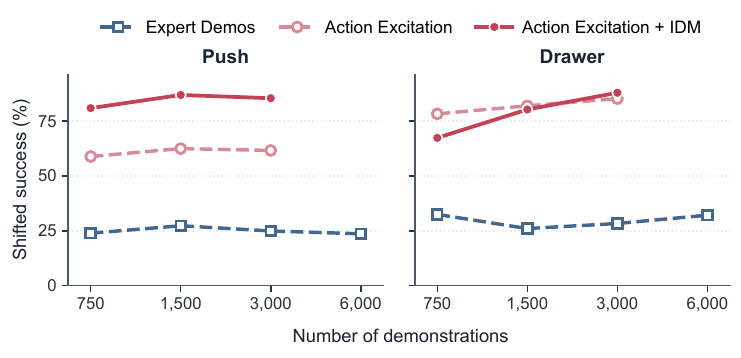}
\end{minipage}%
\hfill%
\begin{minipage}[t]{0.485\textwidth}
\centering
{\reportfont\bfseries\footnotesize\color{trink}(b) Perturbation strength}\par\vspace{2pt}
\includegraphics[width=\linewidth]{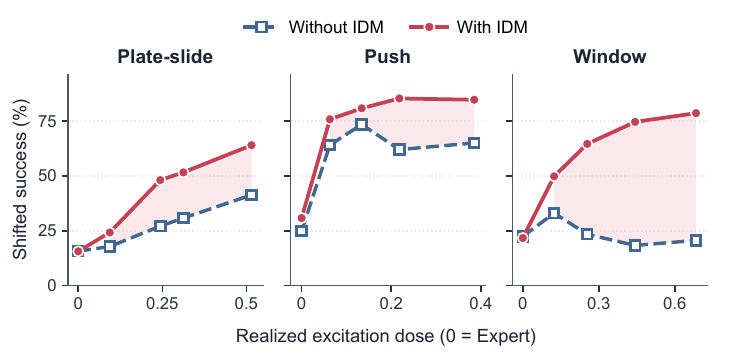}
\end{minipage}
\vspace{-2pt}
\caption{\textbf{Data scaling and perturbation strength.} \textbf{(a)}~Shifted-goal success with different numbers of demonstrations: training on $750$ perturbed demonstrations already outperforms $6{,}000$ expert demonstrations on both Push and Drawer. \textbf{(b)}~Shifted-goal success under different noise strengths, where dose is the mean squared difference between executed actions and expert commands ($0$ for expert demonstrations).}
\label{fig:scaling}
\end{figure}

\textbf{Amount of Data and Noise Strength.}
Collecting more expert demonstrations does not fix continuation bias (\cref{fig:scaling}a).
As expert demonstrations grow from $750$ to $6{,}000$ on Push and Drawer, shifted-goal success stays low on both tasks, whereas \Ours{} already achieves far higher success at $750$ demonstrations and improves further with data.
Varying the perturbation strength (\cref{fig:scaling}b) further highlights why inverse dynamics is needed: without \IDM{}, stronger noise raises success on Plate-slide, levels off on Push, and degrades on Window as collapse intensifies; with \IDM{}, success rises at every nonzero noise level and generally climbs with noise strength across all three tasks.

\textbf{Robustness to Objective and Planning Choices.}
The complementarity between action excitation and inverse dynamics is not sensitive to specific hyperparameter or planning choices.
On Window and Door-lock, removing SIGReg ($\beta = 0$) still leaves \Excited{} collapsed while adding \IDM{} restores large gains, and tuning $\beta$ alone without \IDM{} brings little improvement.
The synergy also holds when varying the \IDM{} weight $\lambda$, replacing two-frame \IDM{} with a multi-step head, changing the CEM replanning frequency or planning horizon, or scaling the expert models' CEM proposal to expert-data statistics.

\subsection{Qualitative Planning Rollouts}
\label{sec:ana-cases}

\begin{figure}[!htb]
\centering
\includegraphics[width=0.96\textwidth]{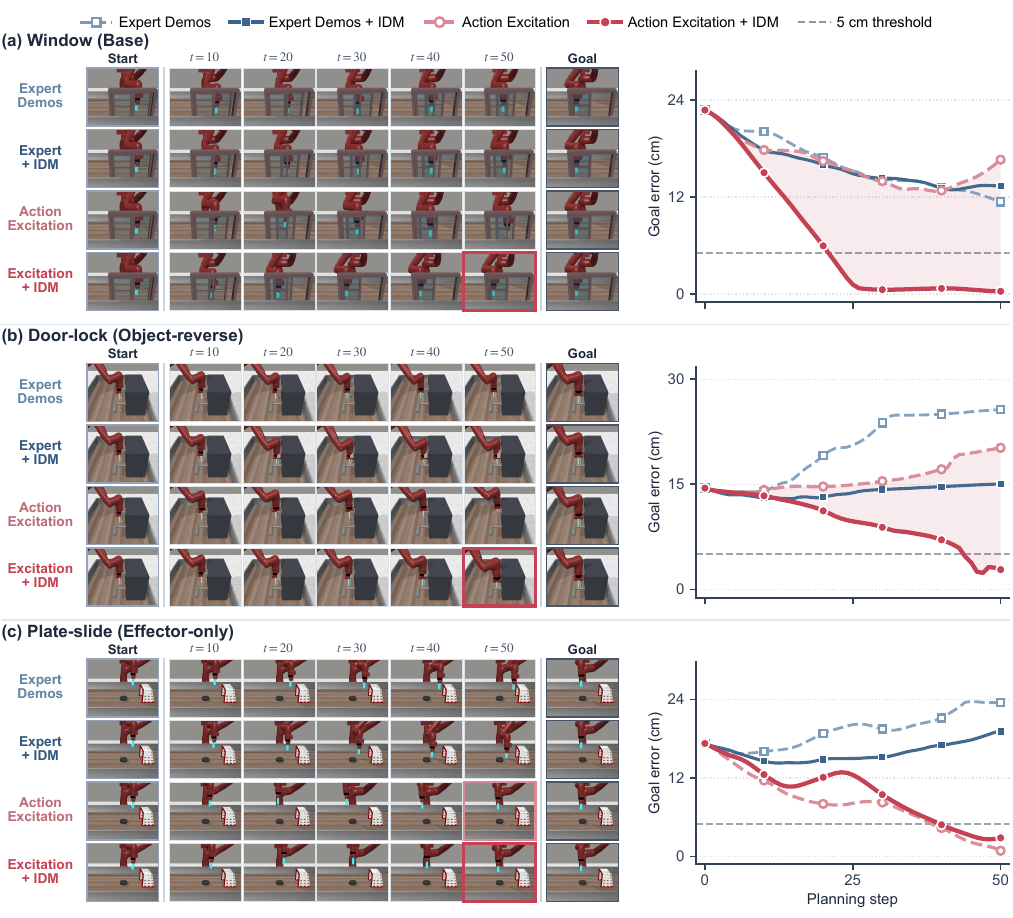}
\vspace{-4pt}
\caption{\textbf{Qualitative rollouts across base, collapse-prone, and effector-only splits.}
\textbf{Left:} shared \textbf{Start} ($t{=}0$), $50$-step CEM rollouts, and \textbf{Goal}, with colored borders at $t{=}50$ marking rollouts that end at the goal.
\textbf{Right:} goal error $\max(\text{hand}, \text{object})$ with the $5$\,cm hand tolerance dashed and the \IDM{} error reduction shaded.
\textbf{(a)}~Window Base, \textbf{(b)}~Door-lock Object-reverse, and \textbf{(c)}~Plate-slide Effector-only.}
\label{fig:case-p1}
\end{figure}

\Cref{fig:case-p1} shows qualitative rollouts across three tasks and goal types.
On Window and Door-lock, both expert-trained models make little progress and \Excited{} alone fails due to collapse, while \Ours{} reaches and holds the goal.
On Plate-slide, where collapse does not occur, \Excited{} alone already succeeds alongside \Ours{}, consistent with \cref{tab:main,fig:diagnosis}.

\section{Theoretical Analysis}
\label{sec:theory}

This section provides the full statements, proofs, and scope of \cref{prop:sec3-forward,prop:sec3-inverse}, together with a linear Gaussian example showing why the forward prediction loss and per-frame SIGReg alone can tie between retaining and discarding an action response.

Fix the data-collection distribution and encoder. Actions and latents are finite-dimensional real vectors, and expectations integrate over sampled transitions. Let $X$ denote the history available to the forward predictor before the action block, $Z$ the current embedding available to the inverse head, and $Z'$ the subsequent embedding, written $Z_{t+1}$ in \cref{sec:method}. Neither $X$ nor $Z$ need determine the simulator state. When evaluating a conditional mean outside training support, we fix a measurable version explicitly; the population risk under the training law does not depend on that choice.

\subsection{Forward Prediction and Candidate Ranking}
\label{sec:theory-forward}

\begin{proof}[Proof of Proposition~\ref{prop:sec3-forward}]
Let $U=v^\top(A-\mathbb E[A\mid X])$ and choose a version $F(x,a)$ of $\mathbb E[Z'\mid X=x,A=a]$. Both $U$ and $F(X,A)$ have finite second moments. The residual $e=Z'-F(X,A)$ has conditional mean zero given $(X,A)$. Since $U$ is measurable given $(X,A)$, the tower property gives $\mathbb E[U\langle e,b\rangle]=0$. Hence
\begin{align*}
 L(P_b)-L(F)
 &=\mathbb E\big[\|e-bU\|^2-\|e\|^2\big]\\
 &=\|b\|^2\mathbb E[U^2]
 =\|b\|^2 q(v).
\end{align*}
The same orthogonality with any square-integrable perturbation to $F$ shows that $F$ minimizes $L$. At fixed $x$, the change to $F(x,a_1)-F(x,a_2)$ is $b\,v^\top(a_1-a_2)$, since the conditional mean of the action cancels. If $q(v)=0$, then $U=0$ almost surely and all predictors $P_b$ agree on training draws, so for any feasible pair with $v^\top(a_1-a_2)\ne0$, varying $b$ yields arbitrary predicted differences at identical population risk. For $q(v)>0$, the identity gives the exact excess risk of this family within any hypothesis class containing $P_b$.
\end{proof}

\textbf{Connection to Measured Directions and Ranking.}
In fixed action units, $q(v)=v^\top\mathbb E[\operatorname{Cov}(A\mid X)]v$, whose minimum over unit vectors $v$ is the smallest eigenvalue of the expected conditional action covariance.
For the realized collection dose $\dose$ defined on primitive actions $a$ relative to $\pi_E(S)$, writing $\bar a(S)=\mathbb E[a\mid S]$ and decomposing $a-\pi_E(S)=(a-\bar a(S))+(\bar a(S)-\pi_E(S))$ makes the conditional cross term vanish, yielding
\[
 d_a\dose=\mathbb E\operatorname{tr}\operatorname{Cov}(a\mid S)
       +\mathbb E\|\bar a(S)-\pi_E(S)\|^2 .
\]
Because the trace aggregates across all action coordinates and clipping contributes to the second term, $\dose$ summarizes total perturbation magnitude rather than constraining any single action direction in isolation.

For the squared terminal cost used by CEM, let $d=z_1-z_2$, $p=(z_1+z_2)/2$, and $g=E(o_g)$. Expanding squares gives
\[
 \|z_1-g\|^2-\|z_2-g\|^2
 =\langle z_1-z_2,z_1+z_2-2g\rangle
 =2\langle d,p-g\rangle .
\]
Accurate candidate ranking therefore depends on both directional alignment of $d$ and placement of the midpoint $p$ relative to the goal $g$.

\subsection{Inverse Dynamics and a Forward-Loss Tie}
\label{sec:theory-inverse}

Fix a data distribution and a frame encoder. Let $A_t\in L^2$, let $v$ be a unit action direction, and let $Y\in L^2$ be a measurable scalar feature of $Z'$. Write $\mathcal G$ for the information generated by $Z_t$ and the retained features of $Z'$ after omitting $Y$, and $\mathcal H=\mathcal G\vee\sigma(Y)$. For either input, $R$ denotes the minimum expected sum of squared action errors over measurable heads. Equalities of random variables hold almost surely.

\textbf{Full Statement of \cref{prop:sec3-inverse} (Deleting a Feature at Fixed Retained Information).}
With $\mu_t=\mathbb E[A_t\mid X_t]$, $U=v^\top(A_t-\mu_t)$, and $q=q(v)$ from \cref{eq:cond-var}, assume
\[
 \mathbb E[v^\top A_t\mid\mathcal G]=v^\top\mu_t,\qquad
 Y_0=Y-\mathbb E[Y\mid\mathcal G]=\alpha U+\varepsilon,\qquad
 \mathbb E[U\varepsilon]=0,\qquad \mathbb E[\varepsilon^2]=\sigma^2 .
\]
Let $\mu_1=\mathbb E[A_t\mid\mathcal G]$ and $\mu_2=\mathbb E[A_t\mid\mathcal H]$. Then
\begin{align*}
 R(\mathcal G)-R(\mathcal H)
 &=\mathbb E\|\mu_2-\mu_1\|^2
 \ \ge\ \mathbb E[(v^\top(\mu_2-\mu_1))^2],\\
 \frac{\alpha^2q^2}{\alpha^2q+\sigma^2}
 &\le \mathbb E[(v^\top(\mu_2-\mu_1))^2]\le q .
\end{align*}
At zero denominator the fraction denotes zero. The deletion cost along $v$ is zero at $q=0$ and is $q$ for a noiseless response with $\alpha\ne0$. The vector cost equals the directional cost exactly when $(I-vv^\top)(\mu_2-\mu_1)=0$.

\begin{proof}[Proof of Proposition~\ref{prop:sec3-inverse}]
For nested inputs, expand $A_t-\mu_1=(A_t-\mu_2)+(\mu_2-\mu_1)$. The cross term vanishes conditional on $\mathcal H$. The same orthogonality shows that each conditional mean minimizes its squared risk. The first identity follows, including the original next-frame identity when $\mathcal G=\sigma(Z_t)$ and $\mathcal H=\sigma(Z_t,Z')$. Decomposing the conditional-mean change along $v$ and its orthogonal complement gives the vector inequality and its equality condition. The alignment assumption gives $\mathbb E[U\mid\mathcal G]=0$ and $v^\top(\mu_2-\mu_1)=\mathbb E[U\mid\mathcal H]$. Conditional Jensen bounds the second moment of this last variable by $q$. Since $Y_0$ is $\mathcal H$-measurable,
\[
 (\alpha q)^2
 =\big(\mathbb E[U Y_0]\big)^2
 =\big(\mathbb E[\mathbb E[U\mid\mathcal H]Y_0]\big)^2
 \le \mathbb E[\mathbb E[U\mid\mathcal H]^2] (\alpha^2q+\sigma^2).
\]
If $\alpha^2q+\sigma^2=0$, then $Y_0=0$ and $\mathcal H=\mathcal G$ up to null sets. Otherwise equality in the directional lower bound holds exactly when $\mathbb E[U\mid\mathcal H]=\alpha qY_0/(\alpha^2q+\sigma^2)$. One sufficient case is that $(U,\varepsilon)$ is jointly Gaussian and the pair is independent of $\mathcal G$. Gaussian regression on $Y_0$ then gives this conditional mean. At $\sigma=0$ and $\alpha\ne0$, $Y_0/\alpha=U$ directly, with no distributional assumption.
\end{proof}

\begin{example}[A linear Gaussian forward-loss tie broken by \IDM{}]
\label{ex:forward-tie}
For each $\alpha\ne0$ and $\sigma>0$, there exists a fixed linear Gaussian transition system in which, for every variance $q\ge0$, two shared frame encoders can retain or discard the immediate action response with equal optimized forward risk and equal population per-frame SIGReg. With coordinate-summed squared errors, adding \IDM{} with weight $\lambda>0$ favors the retaining encoder by $\lambda\alpha^2q^2/(\alpha^2q+\sigma^2)$ whenever $\alpha^2q>0$.

Specifically, fix $\alpha\ne0$, $\sigma>0$, and an action vector $M$, and let $C_t,G_t,\epsilon_t,\eta_t$ be independent standard normal scalars, independent across time. With a two-sided sequence to specify the first frame, set
\begin{align*}
 A_t &= M C_t+\sqrt q\,v G_t, & L_{t+1}&=C_t,\\
 Y_{t+1}&=\alpha v^\top(A_t-M C_t)+\sigma\epsilon_{t+1},
 & N_{t+1}&=\sigma\eta_{t+1}.
\end{align*}
The transition law stays fixed as $q$ varies in the collection policy. For each $q$, let $\tau^2=\alpha^2q+\sigma^2$ and $\ell_k=\sqrt{1-k^2}$ ($-1\le k\le1$), and apply the same map to every frame $o_t=(C_t,L_t,Y_t,N_t)$:
\[
 Z_t=E_k(o_t)=(C_t,V_t),\qquad
 V_t=\big[kY_t+\ell_k(\alpha\sqrt q\,L_t+N_t)\big]/\tau .
\]
Each current history contains $C_t$ and is independent of $G_t$, hence $\mu_t=MC_t$ and $q(v)=q$ for every $k$. At fixed context and transition noise, adding $s v$ to $A_t$ shifts $Z'$ by $(0,k\alpha s/\tau)$, so $E_0$ discards the immediate action response and $E_1$ retains it.

Given $(X_t,A_t)$, the forward conditional mean is $F=(0,(k\alpha U+\ell_k\alpha\sqrt q\,C_t)/\tau)$, and the two residual coordinates $C_{t+1}$ and $\sigma(k\epsilon_{t+1}+\ell_k\eta_{t+1})/\tau$ have expected squared norm $1+\sigma^2/\tau^2$, independent of $k$. Moreover, $Z_t$ has law $\mathcal N(0,I_2)$ for every $k$, giving identical population per-frame SIGReg. For the inverse head, $(Z_t,C_{t+1})$ reveals $MC_t$ and is independent of $U$ and the new noises, giving baseline risk $q$. Observing $V_{t+1}$ is equivalent to observing $\tau V_{t+1}-\ell_k\alpha\sqrt q\,C_t = k\alpha U+\sigma(k\epsilon_{t+1}+\ell_k\eta_{t+1})$, whose two-frame risk by \cref{prop:sec3-inverse} is $q-k^2\alpha^2q^2/(k^2\alpha^2q+\sigma^2)$. Taking $k=0$ versus $k=1$ yields the stated gap $\lambda\alpha^2q^2/(\alpha^2q+\sigma^2)$; for $q>0$ and $\sigma>0$, the risk strictly decreases with $k^2$, so $k=\pm1$ minimize the joint loss in this family (and at $\sigma=0$, $E_0$ retains risk $q$ while any $k\ne0$ recovers $U$ exactly).
\end{example}

\textbf{Scope and Assumptions.}
\Cref{prop:sec3-inverse} assumes agreement of the two directional conditional means ($\mathbb E[v^\top A_t\mid\mathcal G]=v^\top\mu_t$); without agreement, the same proof applies using $v^\top A_t-\mathbb E[v^\top A_t\mid\mathcal G]$ as the innovation. Nothing in the proposition requires Gaussian noise, independence, or an encoder derivative. For two equal-dimension encoders with matched per-time marginal latent laws under the same data distribution, population per-frame SIGReg agrees and optimized forward losses agree exactly when $\mathbb E\|F\|^2$ matches. In \cref{ex:forward-tie}, adding \IDM{} increases the objective gap (discarding minus retaining) by $\lambda\alpha^2q^2/(\alpha^2q+\sigma^2)$, which strictly increases with $q$ for fixed $\alpha\ne0$ and $\sigma>0$. Turning a retained response into closed-loop planning success still requires accurate multi-step rollouts and candidate ranking, as evaluated empirically in \cref{sec:exp,sec:analysis}.

\FloatBarrier

\section{Conclusion}
\label{sec:conclusion}

We show that JEPA world models trained on expert demonstrations learn continuation rather than consequences, because the expert's action is nearly determined by the state.
Our analysis shows that their predictions respond to the action, but not in the direction of its true effect.
A²-JEPA combines action excitation in data collection with action inference through inverse dynamics in training, which substantially improves planning toward shifted goals on seven manipulation tasks, without changing the model or planner at deployment.
Action excitation also benefits most other planners and world models we test, so the problem is not specific to LeWM.

Our results also suggest three lessons for building world models.
First, evaluating only on goals along expert trajectories can hide this problem, so evaluations should also include goals beyond them.
Second, how data are collected can matter more than the amount of data, and the executed actions should be recorded instead of expert commands.
Third, the data and the training objective should be designed together, since inverse dynamics brings little gain on expert data but becomes much more effective once actions vary.

Our study also leaves several directions open.
Our experiments use simulated tasks in which an expert can be queried during data collection.
Bringing varied actions to fixed offline datasets, adapting the noise to each task, or replacing the expert with a learned policy could make action excitation more widely applicable.
Combining action excitation with exploration methods that collect data without an expert is another promising direction.
On the theoretical side, characterizing when joint training leads to collapse remains an open question.
Finally, applying A²-JEPA to longer tasks and broader domains is an important next step.

\bibliographystyle{unsrtnat}
\bibliography{preprint_src/references}

\end{document}